\documentclass[letterpaper, 10 pt, conference]{ieeeconf}  

\IEEEoverridecommandlockouts                              

\usepackage{graphicx}
\usepackage{amsmath} 
\usepackage{amssymb}  
\usepackage{amsmath}
\usepackage{booktabs}
\PassOptionsToPackage{hyphens}{url}
\usepackage{hyperref}
\usepackage{xcolor}
\title{\LARGE \bf
Revisiting Exo2Ego in Robotics: Single-Step vs. Multi-Step Spatial Perspective Synthesis
}

\author{%
Mouad Abrini and Mohamed Chetouani%
\\
\textit{Institut des Syst\`emes Intelligents et de Robotique (ISIR), Sorbonne Universit\'e} \\
Paris, France \\
{\ttfamily \{mouad.abrini, mohamed.chetouani\}@isir.upmc.fr}
}

\begin{document}

\maketitle
\thispagestyle{empty}
\pagestyle{empty}

\begin{abstract}
In human-robot interaction, robots often need to render a scene from a human's point of view to effectively collaborate. Recent approaches increasingly rely on multi-step generative models, such as diffusion, to synthesize these spatial perspectives. However, the literature, especially in robotics, often overlooks whether the underlying exocentric-to-egocentric mapping is genuinely highly ambiguous or largely deterministic. In this work, we investigate the boundary of when iterative generation is actually necessary. We benchmark direct prediction against conditional flow matching and diffusion models in simulated and real-world robotic datasets. Our empirical results reveal a clear perception-distortion trade-off: for well-defined mappings without occlusions, a single-step transport model or direct prediction accurately synthesizes the target view, rendering multi-step refinement redundant. Conversely, when scenes introduce ambiguity or occlusion, multi-step inference becomes beneficial for hallucinating plausible missing details, improving perceptual metrics while pixel-level metrics change little. By mapping these capabilities, including a latent flow-matching variant for high-resolution images, our results suggest a practical guideline for robotic perspective synthesis: single-step models are a strong default for structurally precise, near-deterministic mappings, whereas multi-step generative refinement is beneficial in contexts characterized by ambiguity and occlusion.

\end{abstract}

\section{INTRODUCTION}
\begin{figure*}[t]
\vspace{0.5\baselineskip}
  \centering
  \includegraphics[width=0.8\textwidth]{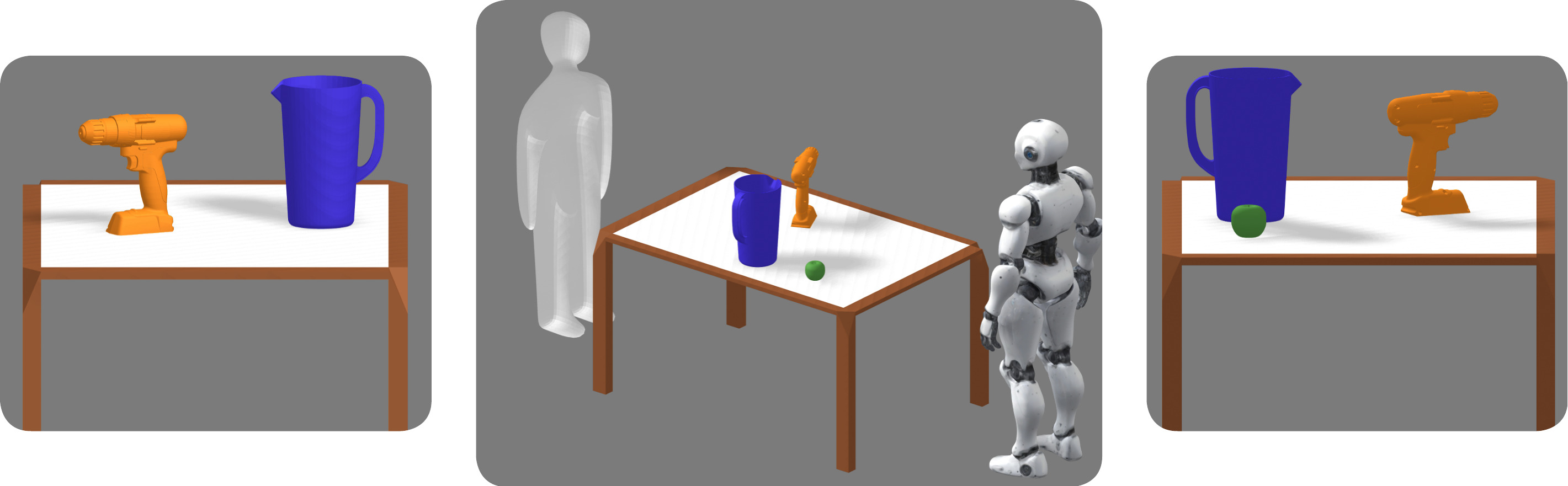}
  \caption[Tabletop perspective taking scenario]{Tabletop perspective taking scenario. From left to right: the humans' view of the scene, the setup with the human and robot around the table, and the corresponding view from the robot’s perspective. This illustrates the exo$\rightarrow$ego translation task: Given the robot's view, the model must generate what the human would see from their viewpoint}
  \label{fig:teaser}
\end{figure*}
Adopting a decentered, robot-centric perspective is significantly more demanding for humans than relying on their own egocentric view. Therefore, there is a need for robots to render a scene from another point of view (what would I see from the human's viewpoint? see Figure \ref{fig:teaser}). Classical diffusion models improve fidelity with many refinement steps, but this slows down inference time. We revisit this task in a deterministic setting, where a third-person image effectively maps to a single first-person target. Our approach trains a flow matching model \cite{lipman2023flowmatchinggenerativemodeling} with straight-path transport between the two views, and we find that how well the model learns this direction matters more than how many iteration steps are applied. In this mode, in which diversity is limited, a single update already generates a correct view if the model has learned the right direction. We validate this across simulated and real-robot datasets, and show a latent variant for high-resolution images.\\
Cognitive science distinguishes two levels of spatial perspective taking \cite{kessler_two_2010, 10309579}: understanding that an object may be visible from one viewpoint but not another, and imagining the whole scene from another viewpoint, which requires a virtual embodied rotation (see Figure \ref{fig:teaser}).\\
In shared workspaces, a robot often needs to adopt the human's view quickly, for example, to check their line-of-sight, hand pose, or object reachability. Recently, the field has turned to generative approaches like diffusion models to handle the ambiguity inherent in cross-view translation for robotics \cite{spisak2024diffusingelsesshoesrobotic}. While these models can produce high-fidelity images, their inference cost grows with the number of iterative refinement steps. More importantly, the current literature often defaults to these heavy generative priors even when the specific task environment features limited diversity, resulting in a nearly deterministic mapping where one input view effectively determines one output \cite{spisak2024diffusingelsesshoesrobotic}.\\

In this paper, we aim to clarify this boundary: if we train a transport model well, do we still need dozens of generative steps? While predicting a target view is fundamentally ill-posed, as monocular images hide 3D information requiring a learned prior, many standard robotic scenarios do not exhibit heavy occlusion \cite{spisak2024diffusingelsesshoesrobotic}. We hypothesize that for such near-deterministic environments, simple direct prediction is sufficient. Conversely, multi-step generation may be beneficial in scenarios where ambiguity requires the model to hallucinate plausible structures. Throughout, we use ``ambiguity'' broadly to mean uncertainty about the target given the condition. This uncertainty can be caused by occlusion, unseen configurations or a distribution shift, and we do not isolate occlusion as its only cause. By systematically evaluating these models, we highlight a clear perception-distortion trade-off in perspective synthesis, where iterative steps improve generation (FID, LPIPS) in ambiguous scenes, while single-step models excel at structural accuracy (SSIM, PSNR) in deterministic ones.\\
We present our contributions as follows:
\begin{itemize}
    \item A systematic comparison of direct (single-step) prediction, conditional flow matching and diffusion for exo-to-ego synthesis under a shared U-Net backbone, characterizing when iterative inference helps. The individual components are standard.
    \item We evaluate our models on NICOL \cite{kerzel2023nicolneuroinspiredcollaborativesemihumanoid}, RH20T \cite{fang2023rh20tcomprehensiveroboticdataset} (with a stricter task-level split in addition to frame-level), and compare our models against state-of-the-art baselines on these benchmarks.
    \item We introduce a novel tabletop dataset with occasional occlusions to qualitatively explore latent flow matching.
\end{itemize}

\section{Related works}
\subsection{Exo2ego mapping}
In robotics, the ability to predict an egocentric view from an exocentric image can prove beneficial for perception, planning, and interaction in the real world. Learning this mapping can also be a useful training signal for policies that need realistic first-person sensory input without constantly moving the robot in the physical world. In fact, in imitation learning for example, if the robot can observe the human making a demonstration, it can definitely benefit from the egocentric view of the human, as it makes it easier to align states and actions \cite{jangir2022lookcloserbridgingegocentric, kareer2024egomimicscalingimitationlearning, thatipelli2025egocentricexocentricmethodsshort, bahety2025safemimicsafeautonomoushumantorobot}

\subsection{Cross-View Perspective generation}
For novel view synthesis, geometry based learning methods used multiple images of the scene in order to reconstruct an image from a different viewpoint. One popular method to achieve that is Neural Radiance Fields (NeRF) \cite{mildenhall2020nerfrepresentingscenesneural} and its adaptations \cite{niemeyer2021regnerfregularizingneuralradiance, yu2021pixelnerfneuralradiancefields} that aim to extract 3D features from 2D images, using either one or several images during testing. Unfortunately, they highly struggle when it comes to reconstructing views that have a large difference in perspective or when there's a lot of uncertainty due to occlusions, for example \cite{niemeyer2021regnerfregularizingneuralradiance, yu2021pixelnerfneuralradiancefields, gu2023nerfdiffsingleimageviewsynthesis}. For this reason, there was a shift to using generative models in order to handle ambiguity and higher view discrepancy between egocentric and exocentric views. This was tackled using image-to-image translation models \cite{isola2018imagetoimagetranslationconditionaladversarial}. \cite{regmi2018crossviewimagesynthesisusing} introduced GAN based architectures (X-Fork and X-Seq) that use semantic segmentation maps to guide the cross-view mapping. \cite{tang2019multichannelattentionselectiongan} extended this idea with SelectionGAN, introducing multi-channel attention to better handle viewpoint changes. More recently, \cite{9857267} introduced Parallel GAN (P-GAN) with dual generators to enforce cycle consistency, ensuring that an image translated to a target domain can be faithfully reconstructed back to its original source. It achieved higher image fidelity over single-view translation baselines like Pix2Pix \cite{isola2018imagetoimagetranslationconditionaladversarial} and CycleGAN \cite{zhu2020unpairedimagetoimagetranslationusing} on the Exo-Ego dataset \cite{elfeki2018personpersondatasetbaselines}. However, most of these approaches require access to ground truth semantic maps, which is quite a constraining requirement. \cite{9857267} did not need these conditions, but their model was later outperformed due to the inherent limitation of GANs related to mode collapse that hurts sample diversity, and challenging training dynamics \cite{lin2018pacganpowersamplesgenerative, bai2019approximabilitydiscriminatorsimpliesdiversity}.

\subsection{Diffusion models for Perspective view synthesis}
Due to the GAN limitations mentioned above, the research focus has shifted to using diffusion models for exo2ego view synthesis. Several approaches combine the strengths of both generative and geometric methods by integrating geometric priors into the diffusion process to improve cross-view consistency. \cite{DBLP:conf/eccv/ChengLWDTBG24} proposed 4Diff, a 3D-aware diffusion model for exo2ego translation. It works via egocentric point-cloud rasterization and feeds this as a condition to a transformer based diffusion model.
NerfDiff \cite{gu2023nerfdiffsingleimageviewsynthesis} tackles the ill-posed problem of generating novel views of a 3D scene from a single input image. To achieve this, it employs a method that jointly learns a Neural Radiance Field (NeRF) representation of the scene and a 3D-aware diffusion conditional model. The diffusion model generates virtual views that iteratively guide the NeRF model. This nested optimization is essential for enforcing multi-view consistency. However, this nested optimization makes inference costly.
When multiple camera views are available, combining them can improve performance. \cite{liu2024exocentrictoegocentric} introduced Exo2Ego-V, a diffusion based video generation model that uses four exocentric views to predict an egocentric video. Another approach is EgoExo-Gen \cite{xu2025egoexogenegocentricvideoprediction}, which focuses on cross-view video prediction with semantic guidance. It first predicts egocentric hand-object interaction masks, then uses them to guide a conditional diffusion model. \cite{luo2024shoesliftingegocentricperspective} estimates hand poses from the exo view and uses a sequence to sequence transformer in order to predict the hand poses in the ego view, which are then used to assist exo2ego view prediction.\\
In \cite{spisak2024diffusingelsesshoesrobotic}, they employ a conditional diffusion model for translating a third-person view of a robot into a first-person perspective. The method relies on the standard iterative denoising process inherent to diffusion models. They show that their model outperforms gan-based models like Pix2Pix and CycleGAN on robotic datasets.
\subsection{Flow matching}
Flow matching \cite{lipman2023flowmatchinggenerativemodeling} frames generative modeling as transporting samples from a prior $p_{init}$ to a target $p_{data}$ via an ordinary differential equation (ODE) governed by a time-dependent vector field $u_{\theta}(x,t)$. In this work, we use Conditional Flow Matching (CFM) with a noise-free, straight-line (rectified-flow) path \cite{lipman2023flowmatchinggenerativemodeling, liu2022flowstraightfastlearning}. Given $x_0\sim\mathcal{N}(0,I)$ and $x_1\sim p_{data}$, we define the interpolation state as $x_t=(1-t)x_0+tx_1$.

Because the conditional target velocity simplifies to a constant $u_t^\star=x_1-x_0$, the marginalization trick \cite{lipman2024flowmatchingguidecode} allows training to reduce to a straightforward supervised regression:
\begin{equation}
\label{eq:loss}
\begin{split}
    \mathcal{L}_{CFM}(\theta) ={}& \mathbb{E}_{t\sim U[0,1]} \mathbb{E}_{x_0\sim \mathcal{N}(0,I),x_1\sim p_{data}} \\
    & \Vert u_{\theta}(x_t,t)-(x_1-x_0)\Vert^2
\end{split}
\end{equation}
Unlike classical diffusion, this formulation does not require a complex noise schedule. It provides straight trajectories that are conditionally optimal-transport (OT) optimal, empirically enabling faster sampling via deterministic ODE integration.

\section{Methods}
\subsection{Models and Baselines}
\begin{figure*}
\vspace{0.5\baselineskip}
    \centering
    \includegraphics[width=0.8\linewidth]{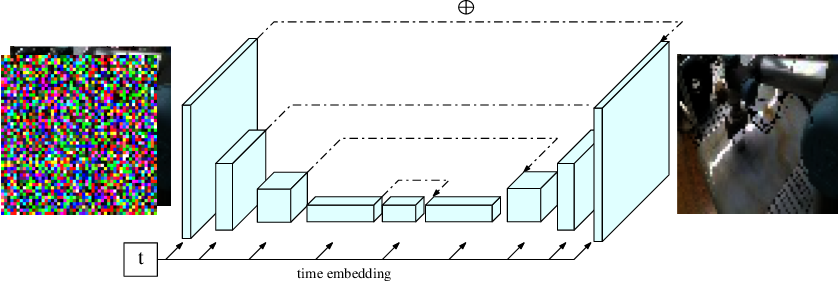}
    \caption{General architecture of the U-net}
    \label{fig:arch}
\end{figure*}

Throughout the paper, sampling uses Euler integration with a uniform grid of NFE $\in \{1,2,4,8,16, 32, 50\}$, identical for all iterative models, unless stated otherwise. One-step means a single Euler update from $t=0\rightarrow1$. The main architecture used across different model variants is shown in Figure \ref{fig:arch}.
\subsubsection{\textbf{One-step prediction model}}
This model uses a U-Net architecture \cite{ronneberger2015unetconvolutionalnetworksbiomedical}, with a contracting path for contextual feature extraction and an expanding path for precise localization. Skip connections link corresponding encoder-decoder layers, passing high-frequency details from the conditioning image $x_{cond}$ directly to the decoder. We train the network to predict the residual transformation $\Delta x$ between the conditioning and target views and form the final estimate as $x_{cond} + \Delta x$. We use residual prediction over direct regression to $x_{tgt}$ because it lets the skip connections carry fine structure (edges, textures) intact from $x_{cond}$, while the convolutional blocks focus on modeling only the view-dependent changes.\\
Concretely, we use a compact U-net over $64\times64$ images with input (B, 3, 64, 64) formed by $x_{cond}$. A $3\times3$ convolutional layer maps $3\rightarrow 128$ channels, followed by four downsampling stages with two residual blocks each and channel widths $128\rightarrow128\rightarrow256\rightarrow256$. The up path mirrors the encoder (with skip connections), progressively upsampling back to $64\times64$ with widths $256\rightarrow256\rightarrow128\rightarrow128$. A final $3\times3$ conv maps $128\rightarrow3$ channels to produce $\Delta x$.

\subsubsection{\textbf{Flow Matching model}}
For this model we use the same U-net as before but this time it takes as input the interpolant $x_t=(1-t)\epsilon+tx_1$ with $\epsilon\sim\mathcal{N}(0,I)$, the time t, and the conditioning image $x_{cond}\in\mathbb{R}^{3\times H\times W}$. The conditioning is spatial: we concatenate $x_t\in\mathbb{R}^{3\times H\times W}$ along the channel axis to form a 6-channel tensor fed to the first block. The first convolution therefore maps $6\rightarrow 128$ channels. The network follows the usual downsampling/upsampling pathway with skip connections from the encoder to the decoder. Skip connections from down blocks are concatenated into corresponding up blocks. The sinusoidal timestep embeddings are projected and added to each ResNet block. The model outputs a conditional , time-dependent velocity field $u_{\theta}(x_t,t,x_{cond})$ trained with the CFM regression objective. To compute the target velocity and loss according to \ref{eq:loss}, we sample time steps $t$ using both a uniform distribution $\mathcal{U}(0,1)$ and a $\text{Beta}(2,2)$ distribution, giving two model variants. While uniform sampling weighs timesteps equally, the $\text{Beta}(2,2)$ distribution introduces a bell-shaped bias centered at $t=0.5$. This concentrates training on the intermediate steps of the trajectory, where the target velocity field exhibits the highest complexity, rather than the simpler endpoints of pure noise or data. Note that the residual U-Net and the iterative models differ in training objective, so the controlled test of iterative inference is the same model sampled at different NFEs. Both one-step estimators approximate the conditional mean of the target view, which coincides with the target when the mapping is deterministic.

\subsubsection{\textbf{Latent flow matching}}
\label{section:latent}
Finally, we also train a model that uses flow matching latent space to synthesize higher resolution perspectives. Concretely, the high-resolution condition $x_{cond}\in\mathbb{R}^{3\times512\times512}$ is encoded with a pretrained VAE from Stable Diffusion \cite{rombach2022highresolutionimagesynthesislatent}, forming $z_{cond}\in\mathbb{R}^{4\times64\times64}$. 
Furthermore, instead of starting from pure noise $\epsilon\sim\mathcal{N}(0,I)$ and conditioning with $z_{cond}$, we start the interpolation from $z_0=z_{cond} + \sigma \epsilon$, where $\epsilon\sim\mathcal{N}(0,I)$ akin to what is done in \cite{albergo2024stochasticinterpolantsdatadependentcouplings}. We did this because the condition and target are highly correlated, so the transport map would arguably be less complex, speeding up convergence and inference. The U-net takes $z_t$ and $t$ and outputs $u_{\theta}(z_t,t)$, that is used in CFM training loss $\mathbb{E}\Vert u_\theta(z_t,t)-(z_1-z_0)\Vert^2$. After training, sampling consists in solving the ODE starting from the slightly noised condition, after which we obtain $z_{pred}$, which is then decoded using the same VAE to get the high resolution image.\\
For this model, we use a slightly different U-net variant: we add self-attention \cite{vaswani2023attentionneed} at the two deepest resolutions, $16\times16$ and $8\times8$ in both the corresponding down blocks and their mirrored up blocks.

\subsubsection{\textbf{Diffusion model}}
For the diffusion baseline, we use the identical U-Net architecture and spatial conditioning strategy, concatenating the noisy input and condition along the channel dimension. However, the input $x_t$ follows the standard Gaussian diffusion forward process defined by $x_t = \sqrt{\bar{\alpha}_t}x_0 + \sqrt{1-\bar{\alpha}_t}\epsilon$, where $\bar{\alpha}_t$ represents the cumulative product of noise schedule coefficients $1-\beta_t$. Instead of predicting a velocity field, this model parameterizes the original sample $x_\theta(x_t, t, x_{\text{cond}}) \approx x_0$, minimizing the mean squared error in pixel space. We investigate two noise schedule formulations to govern the $\beta_t$ progression: a standard linear schedule, where $\beta_t$ increases linearly, and a cosine schedule \cite{nichol2021improveddenoisingdiffusionprobabilistic}.The cosine schedule introduces noise more gradually than the linear one, improving the signal-to-noise distribution and training stability \cite{nichol2021improveddenoisingdiffusionprobabilistic}. 
\subsubsection{SOTA Baseline}
\label{section:baselines}
We compare our models with the one in \cite{spisak2024diffusingelsesshoesrobotic} in which they used a conditional diffusion model. When trying to reproduce their results, we found that there was a problem in the DDIM sampling as the formula for the predicted noise was incorrect \footnote{Inference code of \cite{spisak2024diffusingelsesshoesrobotic}: \url{https://github.com/knowledgetechnologyuhh/robotic-perspective-taking-with-diffusion/blob/main/inference.py}}. Their implementation computes the predicted noise as
$\epsilon = \frac{\sqrt{\bar{\alpha}_t}\,x_t - \hat{x}_0}{\sqrt{1-\bar{\alpha}_t}}$
instead of the correct
$\epsilon = \frac{x_t - \sqrt{\bar{\alpha}_t}\,\hat{x}_0}{\sqrt{1-\bar{\alpha}_t}}$,
which we use in our evaluations.

\subsection{Datasets}
\subsubsection{Simulated NICOL \cite{kerzel2023nicolneuroinspiredcollaborativesemihumanoid}}
This one was generated using NICOL simulation introduced by \cite{kerzel2023nicolneuroinspiredcollaborativesemihumanoid}. It contains a simulated semi-humanoid robot positioned in front of a table surrounded by two cameras, the first one is linked to the head of the robot, capturing its egocentric view, and the second one facing it, recording the exocentric view. The pose of both arms were uniformly randomized within the joint limits, and were constrained to stay in the visual range of the robot. Two images corresponding to both views were recorded after each randomization step. Furthermore, there were no situations in which the arms were occluded. In total, 10000 image pairs were collected.

\subsubsection{RH20T}
This dataset \cite{fang2023rh20tcomprehensiveroboticdataset} was collected by recording multiple robots performing specific tasks on a data collection platform. It has both proprioceptive readings such as joint angle values and exteroceptive information consisting of camera recordings of the scene, including RGB and depth information from multiple angles. To ensure visual diversity, the background was varied using multiple table covers with complex color patterns and different objects. Overall, the dataset contains demonstrations of more than 140 different tasks. As in the baseline \cite{spisak2024diffusingelsesshoesrobotic}, we made use of the two cameras (cam\_036422060909,
cam\_104122063550) from the RH20T\_cfg3 subset. Unlike \cite{spisak2024diffusingelsesshoesrobotic}, we split the dataset on the task level and not on the frame level (i.e., all frames of a given task are assigned to the same split, so test tasks are unseen during training)\footnote{Authors contacted for confirmation}, in order to avoid data leakage, which would likely happen in the latter, as several frames are very similar to each other. However, for reference, we also include their same splitting strategy.

\subsubsection{Tabletop simulation}
\begin{figure}
\vspace{0.5\baselineskip}
    \centering
    \includegraphics[width=\linewidth]{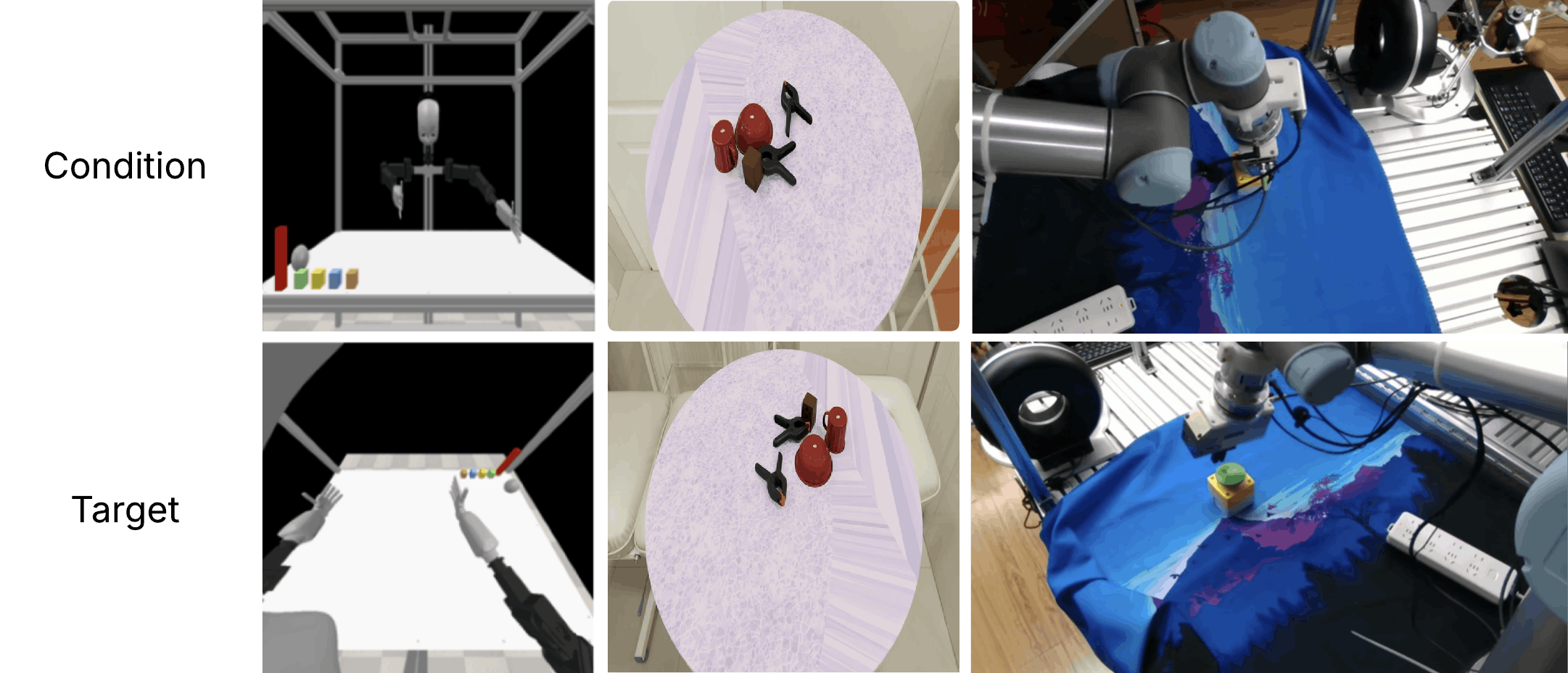}
    \caption[Samples from the three different datasets]{Samples from the three different datasets. From left to right: the NICOL dataset \cite{kerzel2023nicolneuroinspiredcollaborativesemihumanoid}, our tabletop dataset, and the RH20T dataset \cite{fang2023rh20tcomprehensiveroboticdataset}
    \label{fig:datasamples}}
\end{figure}

For this task, we introduced a synthetic dataset generated using the Isaac Sim simulator \cite{NVIDIA_Isaac_Sim}, consisting of 8000 tabletop scenes populated with randomized YCB objects. For each scene, the texture, the lighting and the color of the table were randomized. Objects are initialized at distance from the table and are dropped under the effect of gravity. So naturally, there can be some occlusions at times. Two cameras are placed around the table at an angular disparity of 180°. Since the goal is not to generalize to unseen objects, the same YCB objects are present in the training split and test split. However, the texture and layout of objects are kept different. Since there is no baseline to compare against for this newly introduced dataset, we use it to qualitatively investigate the potential of latent flow-matching. This dataset adds value since it includes occlusion.
Figure \ref{fig:datasamples} shows samples from each dataset.
\section{Results}
\subsection{Experimental setup}
For all the results hereafter, 80$\%$ of the datasets were used for training and 20 $\%$ for evaluation. All models were trained to convergence on the same number of epochs with the same batch size, and same optimization hyperparameters.

\subsubsection{Experimental settings}
The following describes the evaluation settings,
\begin{itemize}
    \item For the NICOL dataset, we compare our model (one-step and flow matching variant (uniform)) with \cite{spisak2024diffusingelsesshoesrobotic}, CycleGAN and pix2pix. The metric used is SSIM.
    \item For the RH20T dataset, we compare our models against \cite{spisak2024diffusingelsesshoesrobotic}. Furthermore, we report the results for multiple variants, specifically flow matching with uniform time sampling and with beta time sampling (fm\_uniform and fm\_beta, respectively). Moreover, we add a diffusion model that uses the same architecture as the flow matching variants, with a linear scheduler and a cosine scheduler (diff\_linear and diff\_cosine respectively). We use SSIM, PSNR, LPIPS and FID metrics.
    \item Qualitatively, the tabletop dataset is used to explore the latent flow matching. 
\end{itemize}
\begin{table}
\vspace{0.8\baselineskip}
\centering
\begin{tabular}{llll}
\hline
\textbf{Model}                          & \textbf{SSIM $\uparrow$} \\ \hline
CycleGAN \cite{zhu2020unpairedimagetoimagetranslationusing} &     0.6482    \\ \hline
pix2pix \cite{isola2018imagetoimagetranslationconditionaladversarial} &     0.7134       \\ \hline
Spisak et al. \cite{spisak2024diffusingelsesshoesrobotic} & 0.9773     \\ \hline
ours (one-step residual)    &   0.978       \\ \hline
ours (fm\_uniform)    &   \textbf{0.98 }      \\ \hline
\end{tabular}
\caption{Results on the NICOL dataset. Structural similarity (SSIM) for baselines and our methods. All methods use a single step (NFE = 1).}
\label{tab:chp4_table1}
\end{table}
\begin{table*}
\vspace{0.5\baselineskip}
    \centering
    \begin{tabular}{lcccc}
        \toprule
        \textbf{Model} & \textbf{SSIM} $\uparrow$ & \textbf{LPIPS} $\downarrow$ & \textbf{PSNR} $\uparrow$ & \textbf{FID} $\downarrow$ \\
        \midrule
        \multicolumn{5}{l}{\textit{Frame Level Evaluation}} \\
        Spisak et al. \cite{spisak2024diffusingelsesshoesrobotic} & 0.7628 & - & - & - \\
        ours - fm\_uniform (Frame Level) & \textbf{0.9487} & - & - & - \\
        \midrule
        \multicolumn{5}{l}{\textit{Task Level Evaluation}} \\
        Spisak et al. \cite{spisak2024diffusingelsesshoesrobotic} (1 step) & 0.5647 & 0.2854 & 16.93 & 129.48 \\
        ours - fm\_uniform (1 step) & 0.6159 & 0.2449 & \textbf{17.23} & 79.61 \\
        Spisak et al. \cite{spisak2024diffusingelsesshoesrobotic} (16 steps) & 0.5836 & 0.2532 & 16.56 & 77.12 \\
        ours - fm\_uniform (16 steps) & 0.6167 & \textbf{0.2325} & 16.84 & \textbf{56.96} \\
        One-step residual model (ours) & \textbf{0.6295} & 0.2436 & 17.15 & 78.5 \\
        \bottomrule
    \end{tabular}
    \caption{Comparison of SSIM, LPIPS, PSNR, and FID scores on RH20T. Frame-level results (top) are optimistic due to temporal leakage and are shown for comparability with \cite{spisak2024diffusingelsesshoesrobotic}. Under the task-level split (bottom), our models outperform \cite{spisak2024diffusingelsesshoesrobotic} at equal NFE.}
    \label{tab:evaluation_metrics}
\end{table*}
\subsection{Results on the NICOL dataset}
We consider this dataset the simplest in terms of complexity. As can be seen in Table \ref{tab:chp4_table1}, our two model variants match the performance of the baseline \cite{spisak2024diffusingelsesshoesrobotic} and outperform CycleGAN and pix2pix. In the case of this dataset, the setup is so simple that the models learn to near-perfectly reconstruct the target view, and a single step is already enough in this case. This is the typical deterministic one-to-one mapping, in which there is little room for iterative refinement to improve on a single step. SSIM saturates around 0.98 across the best models.\\

\begin{figure}
\vspace{0.5\baselineskip}
    \centering
    \includegraphics[width=0.8\linewidth]{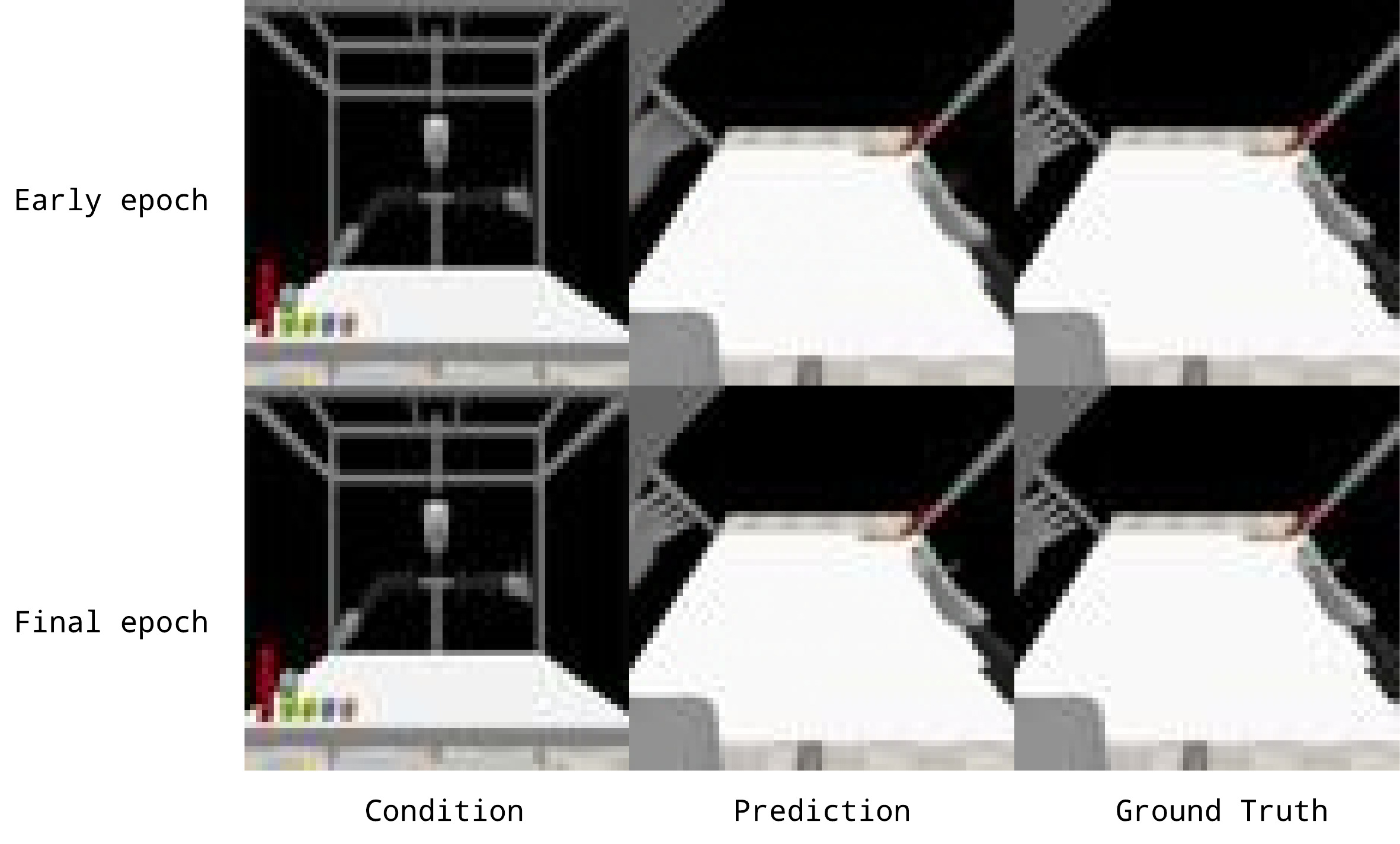}
    \caption[Training progression of the one-step model on the NICOL dataset]{Training progression of the one-step model on the NICOL dataset. Each row shows the conditioned exocentric view (left), the predicted egocentric view (middle), and the ground truth (right)}
    \label{fig:nicolqual}
\end{figure}

Figure \ref{fig:nicolqual} shows a qualitative result on the NICOL dataset using the first model only, as the flow-matching model gives similar results qualitatively. We can see that earlier in training, the model is able to reconstruct the poses of the arms, but the hands are still blurry and fingers are missing. As later epochs, the model learns to reconstruct the high-frequency details.
All in all, absence of occlusion and fixed camera geometry make the mapping deterministic, so step count has little to no effect (fm$\_$uniform reaches SSIM $\approx$ 0.98 at both 1 and 16 steps).

\begin{table}
    \centering
    \begin{tabular}{lcccc}
        \toprule
        \textbf{Method} & \textbf{FID} $\downarrow$ & \textbf{LPIPS} $\downarrow$ & \textbf{SSIM} $\uparrow$ & \textbf{PSNR (dB)} $\uparrow$ \\
        \midrule
        Spisak \cite{spisak2024diffusingelsesshoesrobotic} & 76.73 & 0.2542 & 0.5811 & 16.48 \\
        fm\_uniform (ours)   & \textbf{56.03} & 0.2335 & 0.6148 & 16.80 \\
        diff\_linear (ours)  & 63.39 & 0.2330 & 0.6189 & 16.99 \\
        diff\_cosine (ours)  & 62.90 & \textbf{0.2312} & \textbf{0.6255} & \textbf{17.07} \\
        fm\_beta (ours)      & 59.81 & 0.2369 & 0.6094 & 16.74 \\
        \bottomrule
    \end{tabular}
    \caption[Quantitative Comparison at Step 50 on RH20T]{\textbf{Quantitative Comparison at Step 50 on RH20T.} We report FID, LPIPS, SSIM, and PSNR. Arrows indicate direction of better performance ($\downarrow$ lower is better, $\uparrow$ higher is better).}
    \label{tab:results_step50}
\end{table}

\subsection{Results on the RH20T dataset}
\subsubsection{Main results}
\begin{figure*}
\vspace{0.5\baselineskip}
    \centering
    \includegraphics[width=0.9\linewidth]{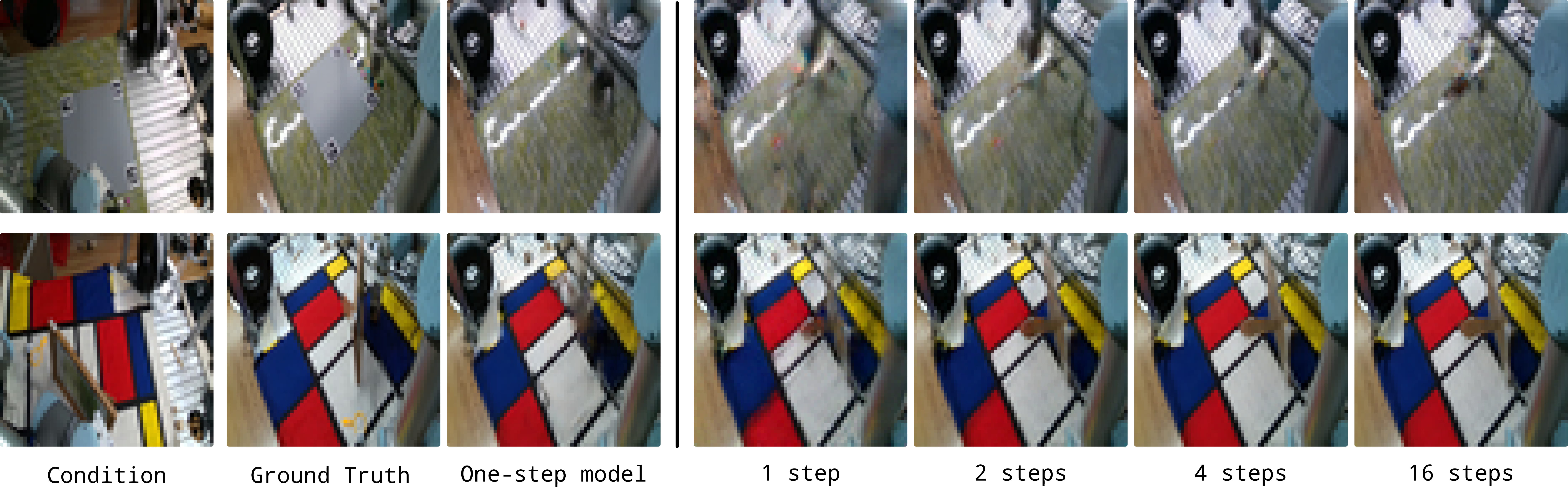}
    \caption[Egocentric view generation on RH20T]{Egocentric view generation on RH20T. Each row shows an example scene: the conditioned exocentric image (left), the ground-truth egocentric view, our one-step model output, and predictions from the flow matching model with increasing numbers of steps (1, 2, 4, 16)}
    \label{fig:rh20tcal}
\end{figure*}

To assess performance in a more realistic setting, we evaluate on RH20T with a frame-level split, where an 80/20 split is applied over all images merged across sequences. This evaluation mode can overestimate the performance of the model because temporally adjacent frames from the same trajectory may land on opposite sides of the split, leaking near-duplicates into test. Therefore, we also report a stricter task-level split that groups by task, so test tasks are unseen during training. Note that RH20T exhibits limited object diversity, unseen-object reconstruction is not our goal here. Results are represented in Table \ref{tab:evaluation_metrics}: at the frame level, our method attains 0.9487 SSIM, substantially exceeding the prior frame-level baseline of \cite{spisak2024diffusingelsesshoesrobotic} (0.7628 SSIM). Since adjacent frames can fall on both sides of this split, this number is an optimistic upper bound, reported only for comparability with \cite{spisak2024diffusingelsesshoesrobotic}. Under the harder task-level split, fm$\_$uniform drops, as expected, to 0.616–0.617 SSIM. The best task-level SSIM (0.6295) is obtained by the one-step residual model (see Table \ref{tab:evaluation_metrics}). 
\begin{figure*}
    \centering
      \includegraphics[width=0.7\textwidth]{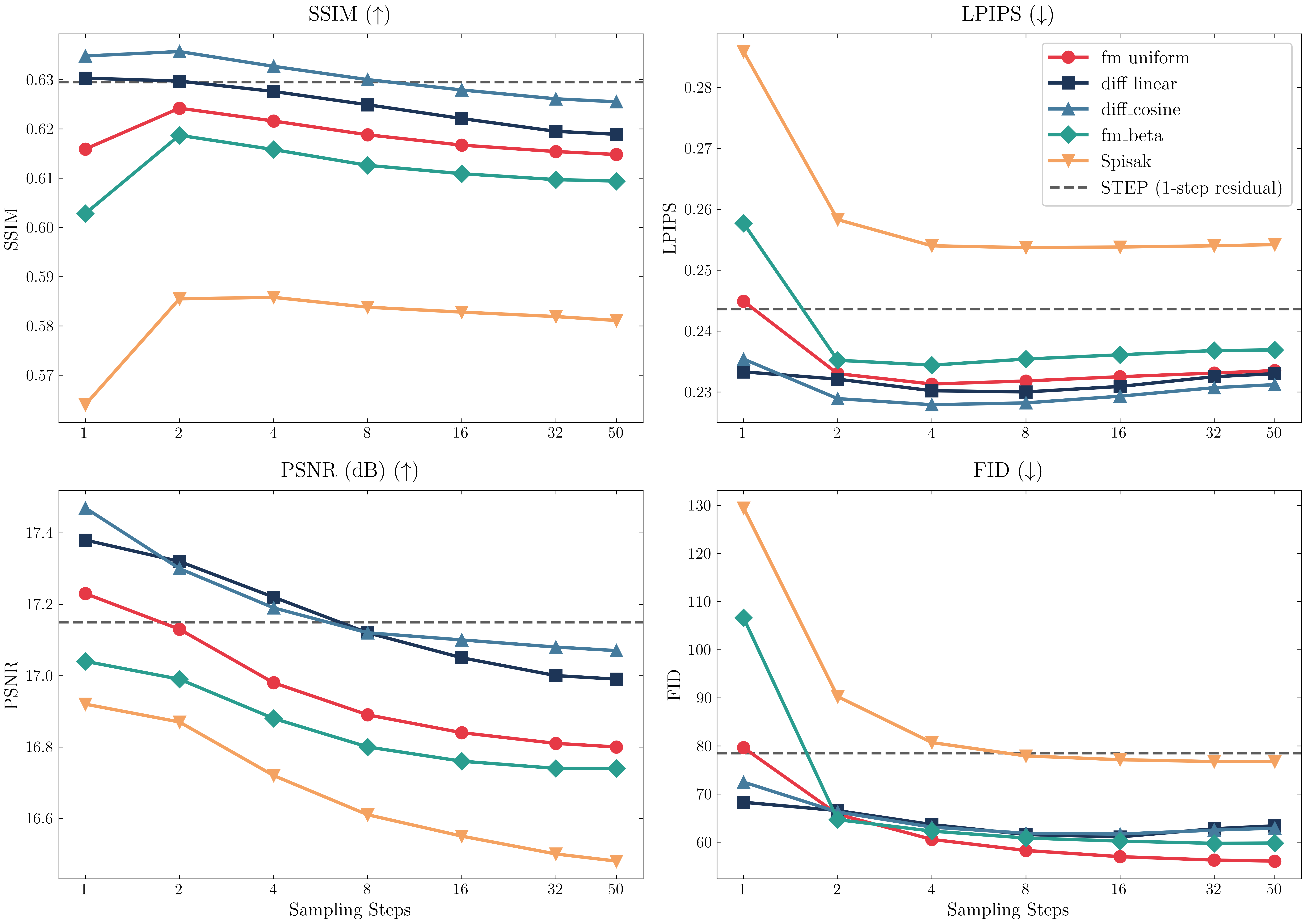}
      \caption{The evolution of the different metrics as a function of sampling steps}
      \label{fig:plot_nfe}
\end{figure*}
The flow-matching variant shows a distinct behavior: while pixel-level metrics like SSIM and PSNR saturate early (achieving 0.61 SSIM at 1 step, matching the SSIM at 16 steps), the FID score continues to improve significantly with more iterations, dropping to 56 at 50 steps, as can be seen in Table \ref{tab:results_step50}. This divergence suggests that standard metrics (SSIM, PSNR) are insufficient to capture the generative refinement provided by the iterative process. Moreover, for all models, as can be seen in Figure \ref{fig:plot_nfe}, the spatial structure is established in the first step, as evidenced by the SSIM and PSNR metrics, but further steps help to improve FID and LPIPS, indicating that iterative refinement mainly improves how realistic and plausible the result looks, rather than its precise pixel-level match. Overall, it can also be seen that FID and LPIPS are negatively correlated with SSIM and PSNR. This occurs because achieving better perceptual quality typically comes at the expense of precise pixel-level matching, known as the Perception-Distortion Trade-off \cite{Blau_2018}.
The qualitative results can be seen in Figure \ref{fig:rh20tcal}. As can be seen, the one step residual model accurately reconstructs the position of the arm but fails to generate the object, because it has never seen it in this configuration before. Notably, although the one-step residual model correctly reconstructs the background and the arm’s position, it produces blur where the frame appears, since it has never encountered the frame in that location during training. In contrast, the flow matching method (uniform) after 4 steps could reconstruct the frame even though its position is slightly wrong. For both models, the flat white object (unseen) positioned on the table (first row) could not be generated.
This is in line with the FID score, which keeps decreasing with more steps for the iterative models, falling well below the one-step reference, suggesting that more steps are needed to generate a plausible view.
\begin{figure*}
    \centering
    \includegraphics[width=0.9\linewidth]{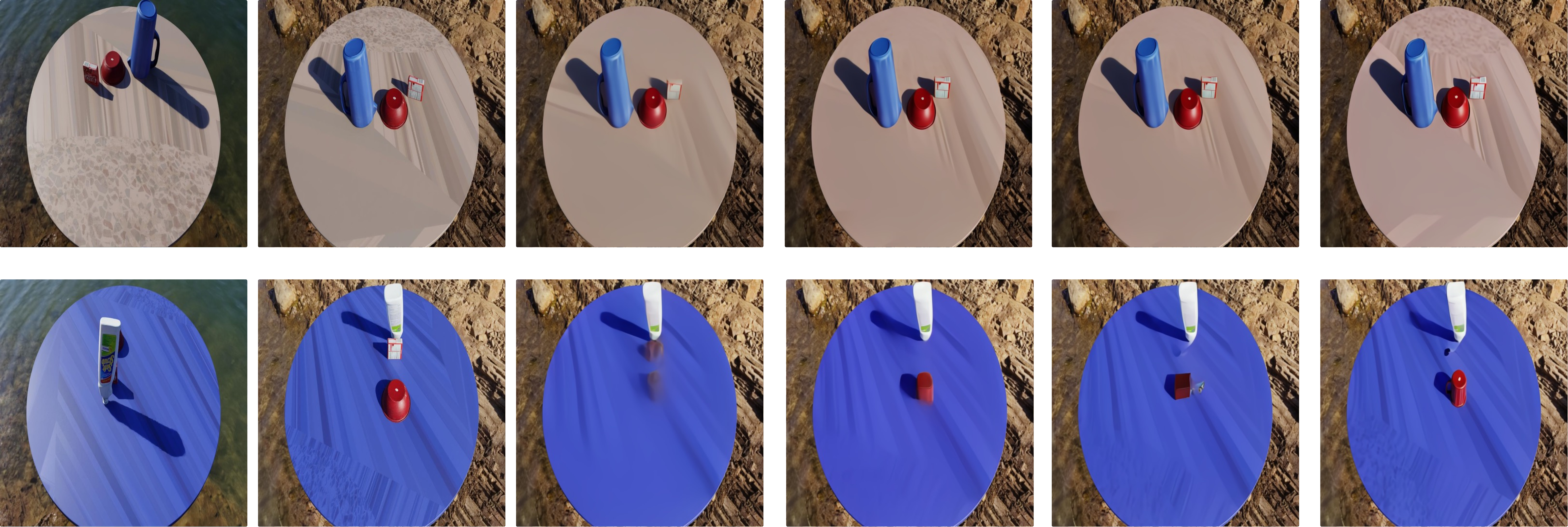}
    \caption[Examples of latent flow-matching on the tabletop dataset]{Examples of latent flow-matching on the tabletop dataset. Each row shows a scene rendered from two viewpoints with varied object configurations. From left to right: the conditioned exocentric view, the ground-truth egocentric view, and predictions with increasing numbers of steps (1, 2, 4, 16)}
    \label{fig:ttqual}
\end{figure*}
\subsubsection[Comparison to Spisak et al. (2024)]{Comparison to \cite{spisak2024diffusingelsesshoesrobotic}}
Our analysis revealed that pixel-space metrics (SSIM, PSNR) alone do not correctly assess the capacity of the models. While our one-step residual model achieved the highest SSIM on the task-level split, fm$\_$uniform achieves the best overall generation quality (lowest FID) at higher step counts.

While the original analysis on the RH20T dataset in \cite{spisak2024diffusingelsesshoesrobotic} suggested that a very high number of sampling steps was required for qualitative improvements, our reproduction experiments indicate otherwise. We identified an inconsistency in the baseline's DDIM implementation, as mentioned in \ref{section:baselines}. Upon correcting this, we observed that their model exhibits high sampling efficiency. However, the performance of the model in \cite{spisak2024diffusingelsesshoesrobotic} was lower than that of all our models, including the diffusion and flow matching variants. We hypothesize that this gap is partly caused by the spatial conditioning strategy. The baseline model uses a dual-encoder architecture in which the exocentric condition reaches the decoder only through skip connections at reduced resolution. In contrast, our models use early fusion by concatenating the condition and the input along the channel dimension directly at the first layer. To separate the effect of the architecture from that of the generative framework, we also trained diffusion models with our architecture. They outperform \cite{spisak2024diffusingelsesshoesrobotic} as well (FID 62.9–63.4 vs. 76.7 at 50 steps), indicating that the gap stems from the architecture rather than from flow matching itself. Within the architecture, we did not ablate the conditioning strategy separately from other differences, such as the placement of self-attention. These differences may also contribute to the gap, although we expect their effect to be smaller. Among our models, fm$\_$uniform obtains the lowest FID (Figure \ref{fig:plot_nfe}), and Beta time sampling brings no clear advantage on this dataset. A likely explanation for the lower performance of fm$\_$beta at 1 step is that the model rarely sees $t \approx 0$ under Beta sampling. However, this could be mitigated by using a mixture sampling strategy, where we sample around the start of the trajectory ($t$ around 0) with a probability of $20\%$ and from the $\text{Beta}(2,2)$ distribution otherwise. This could help the model learn the initial velocity field $v_0$ required for one-step generation. We leave its evaluation to future work.

\subsection{Latent flow-matching on the tabletop dataset}
The previous datasets were used in pixel space. In this work, we reserved the tabletop dataset to explore latent flow-matching as described in \ref{section:latent}. Qualitatively, we visualize reconstructions conditioned on the same input across different number of steps, highlighting texture fidelity and edge consistency in the scenes.  We provide representative side-by-side samples in Figure \ref{fig:ttqual}.
For the deterministic case without occlusions (top row), the model produces a correct view at 1 step already, but as shown in the bottom row, the conditioning view occludes an object, making the target ambiguous. A single step is thus insufficient, but with more refinement, the prediction improves. By 4–16 steps the model produces a high-quality image. The occluded item is red in the condition, and the model preserves this cue, even though it hallucinates the wrong category (red mug/block instead of a red bowl). Overall, these selected examples qualitatively illustrate that latent flow matching can leverage strong conditioning, with a controllable step–quality trade-off. Quantitative evaluation is left for future work.

\section{CONCLUSION}
We revisited exo-to-ego perspective synthesis, asking when multi-step generative inference is needed. A single Conditional Flow Matching step approximates the conditional mean of the target view, which coincides with the target when the mapping is deterministic. Consistent with this, on NICOL a single step already reaches SSIM $\approx$ 0.98, on par with the baseline. On the RH20T task-level split, where the target is less predictable from the condition, additional steps barely changed pixel-level metrics but improved perceptual metrics (FID, LPIPS) for the models we evaluated. These results suggest single-step prediction as a strong default for near-deterministic mappings where structural accuracy matters, while multi-step refinement is worthwhile when the perceptual plausibility of uncertain content matters.\\
\textbf{Limitations.} Ambiguity is not measured or controlled: our datasets also differ in camera setup, visual complexity and object diversity, so the contrast between datasets cannot be attributed to occlusion alone. The tabletop results are qualitative, objects are shared between training and test sets, and we report NFE rather than wall-clock cost. A controlled occlusion study, latency measures and downstream robotic evaluation are left for future work.

\addtolength{\textheight}{-12cm}   

\bibliographystyle{IEEEtran}
\bibliography{IEEEabrv}

\end{document}